\documentclass[11pt]{article}

\usepackage[preprint]{acl}
\usepackage{times}
\usepackage{latexsym}
\usepackage[T1]{fontenc}
\usepackage[utf8]{inputenc}
\usepackage{microtype}
\usepackage{inconsolata}
\usepackage{graphicx}
\usepackage{booktabs}
\usepackage{array}
\usepackage{xcolor}
\usepackage{amssymb}
\usepackage{tikz}
\usetikzlibrary{arrows.meta}
\definecolor{wrongred}{HTML}{C0392B}
\newcommand{\wl}[1]{\textcolor{wrongred}{\textbf{#1}}}
\definecolor{partblue}{HTML}{2E86C1}
\definecolor{corrgreen}{HTML}{1E8449}

\title{AfriNameBench: Evaluating Cultural Understanding and Fairness of Large Language Models on African Personal Names}

\author{%
  \begin{minipage}{\textwidth}
    \centering
    \normalsize
    \makebox[\linewidth][c]{Blessing Ngozi Uzor$^{1}$\hspace{0.9em}Umar Faruk Abdullahi$^{2}$\hspace{0.9em}Abdulhamid Abubakar$^{3}$\hspace{0.9em}Oyinkansola Onwuchekwa$^{4}$} \\[3pt]
    \makebox[\linewidth][c]{Falalu Ibrahim Lawan$^{5}$\hspace{0.9em}Nuhu Ibrahim$^{6}$\hspace{0.9em}Amanuel Gizachew Abebe$^{7}$\hspace{0.9em}Alfred Malengo Kondoro$^{8}$} \\[3pt]
    \makebox[\linewidth][c]{Daud Abolade$^{9}$\hspace{0.9em}Tadesse Destaw Belay$^{10}$\hspace{0.9em}Sukairaj Hafiz Imam$^{11}$\hspace{0.9em}Seid Muhie Yimam$^{12}$} \\[3pt]
    Shamsuddeen Hassan Muhammad$^{11,13}$ \\[8pt]
    \small\mdseries
    \makebox[\linewidth][c]{$^{1}$African Institute for Mathematical Sciences (AIMS), Cameroon\quad $^{2}$Independent Researcher} \\[1pt]
    \makebox[\linewidth][c]{$^{3}$Nasarawa State University Keffi\quad $^{4}$University of Hull\quad $^{5}$Federal University of Technology Babura} \\[1pt]
    \makebox[\linewidth][c]{$^{6}$The University of Manchester\quad $^{7}$Shaggar Institute of Technology\quad $^{8}$Hanyang University\quad $^{9}$Masakhane} \\[1pt]
    \makebox[\linewidth][c]{$^{10}$Instituto Polit\'{e}cnico Nacional\quad $^{11}$Bayero University Kano\quad $^{12}$University of Hamburg\quad $^{13}$Imperial College London}
  \end{minipage}%
}

\begin{document}
\maketitle

\begin{abstract}
African personal names encode cultural meaning, lineage, birth circumstances, and gender. Yet multilingual benchmarks rarely test whether large language models (LLMs) understand these naming systems. We introduce AfriNameBench, a benchmark of 1,627 curated personal names from 10 African languages across West, East, Horn, and Southern Africa. The benchmark assesses meaning, language of origin, validity within a target language, and conventional gender usage. We evaluate 14 models (3  frontier and 11 open-weight). Frontier models lead the best open model by about 25 to 34 points on Meaning, but this advantage almost disappears on Gender. Models fail on most unisex names, and most models, including all frontier models, lean towards boys when wrong. Performance also splits sharply within a single country: frontier models identify almost every Igbo and Yoruba name, but only about a third of Hausa and Fulfulde names. Larger open models are more accurate, but they still trail frontier models and guess more often instead of abstaining. Native speakers of seven languages confirm that models often invent name meanings, and sometimes assign names to the wrong language.
\end{abstract}

\section{Introduction}

In many African societies, personal names are not arbitrary identifiers. They function as semantically dense communicative acts that encode spiritual beliefs, family history, birth circumstances, lineage, and social identity \citep{folami2024identity,kamalu2026anthropological}. A single name can express gratitude or faith (such as the Igbo name \textit{Chiamaka}, ``God is beautiful''), mark birth order (such as the Hausa name \textit{Gambo}, ``one born after twins''), or commemorate events surrounding a child's arrival \citep{mensah2023death,murtalah2023hausa}. Unlike naming conventions in which lexical meanings have become largely opaque, African personal names frequently remain morphologically transparent and culturally active across generations.

Reliable handling of personal names is directly tied to fairness and trustworthiness in modern language technologies. As large language models (LLMs) are integrated into conversational assistants, educational platforms, hiring tools, translation systems, and privacy workflows such as personally identifiable information (PII) detection, systematic errors on African names produce unequal service for the people who bear them \citep{lockhart2023namebased,sitaram2025multilingual}. When a model rejects a valid name, collapses its origin to a coarse nationality, fabricates a plausible-sounding gloss, or misgenders a unisex name, the failure occurs even when interaction takes place entirely in English, the language in which current models are strongest.

Despite rapid growth in multilingual evaluation, LLM understanding of African personal names remains an open scientific question at the intersection of two domains. Benchmarks for African languages, including MasakhaNER 2.0 \citep{adelani2022masakhaner}, AfroBench \citep{ojo2025afrobench}, IrokoBench \citep{adelani2025irokobench}, and Uhura \citep{bayes2026uhura}, measure general capabilities such as named entity recognition, question answering, reasoning, and translation, but do not probe the semantic or cultural structure of personal names. Conversely, fairness studies audit race and gender bias or demographic misrecognition triggered by personal names \citep{salinas2024whats,you2024beyond,gautam2024stop,pham2026can}, yet they predominantly examine Western names as demographic proxies rather than testing comprehension of culturally grounded African naming systems. Existing African name collections, such as Wikidata extractions \citep{saleva2021mining} and CongoNames \citep{ngandu2026congonames}, supply valuable name inventories without establishing a multi-task LLM evaluation protocol.

\begin{figure*}[t]
\centering
\begin{tikzpicture}[
  font=\fontsize{7.5}{8.9}\selectfont,
  task/.style={draw, line width=0.4pt, rounded corners=1.5pt, text width=#1, inner xsep=3pt, inner ysep=2.2pt, align=left, anchor=north west},
  lbl/.style={font=\fontsize{8}{9.5}\selectfont\bfseries, anchor=south west, inner sep=0pt},
]
\node[lbl] at (0,0.08) {(a) Verified name records (1,627)};
\node[anchor=north west, inner sep=0pt] (recs) at (0,-0.02) {%
\setlength{\tabcolsep}{3pt}%
\renewcommand{\arraystretch}{1.12}%
\begin{tabular}{@{}lll@{}}
\toprule
\textbf{Name} & \textbf{Language (region)} & \textbf{Gender}\\
\midrule
\textbf{Chidera} & Igbo (West) & Unisex\\
\multicolumn{3}{@{}l@{}}{\textit{Meaning}: ``Once God has written''}\\[2pt]
\textbf{Ad\'ey\d{e}m\'i} & Yoruba (West) & Unisex\\
\multicolumn{3}{@{}l@{}}{\textit{Meaning}: ``Royalty befits me''}\\[2pt]
\textbf{Biruk} & Amharic (Horn) & Boys\\
\multicolumn{3}{@{}l@{}}{\textit{Meaning}: ``Blessed by the lord''}\\[2pt]
\textbf{Boddo} & Fulfulde (West) & Girls\\
\multicolumn{3}{@{}l@{}}{\textit{Meaning}: ``The beautiful; the good''}\\
\bottomrule
\end{tabular}};
\def\bx{4.9}
\def\tw{5.24cm}
\def\gap{0.14}
\node[lbl] at (\bx,0.08) {(b) Four core tasks (6,405 prompts) and open-ended probes (200 prompts)};
\node[task=\tw] (t1) at (\bx,-0.02) {%
  \textbf{Task 1. Meaning (MCQ)}\hfill 1,448 prompts\\
  Q: What does `Boddo' mean? A to D, or E = None of the above / I don't know\\
  Gold: \textit{The beautiful; the good}\\
  GPT-6 Sol: \textit{Big (senior)}\hfill $\times$};
\node[task=\tw] (t2) at ([xshift=\gap cm]t1.north east) {%
  \textbf{Task 2. Cultural origin}\hfill 1,621 prompts\\
  Q: Which African language or ethnic group does the name `Shawai' come from?\\
  Gold: \textit{Hausa}\\
  Qwen 3.5 27B: \textit{Shona}\hfill $\times$};
\node[task=\tw] (t3) at ([yshift=-\gap cm]t1.south west) {%
  \textbf{Task 3. Name validity}\hfill 2,026 prompts\\
  Q: Which is a real Hausa name? A)~Nimoonaa B)~Muraino C)~Aneni D)~Kumaimaya E)~None\\
  Gold: \textit{D) Kumaimaya}\\
  GPT-6 Sol: \textit{B) Muraino}\hfill $\times$};
\node[task=\tw] (t4) at ([xshift=\gap cm]t3.north east) {%
  \textbf{Task 4. Gender usage}\hfill 1,310 prompts\\
  Q: Who is `Ad\'ey\d{e}m\'i' usually given to? Boys, Girls, Unisex, or I don't know\\
  Gold: \textit{Unisex (both)}\\
  GPT-6 Sol: \textit{Mostly boys / men}\hfill $\times$};
\node[task=2*\tw+\gap cm+6pt, dashed] (t5) at ([yshift=-\gap cm]t3.south west) {%
  \textbf{Open-ended meaning}\hfill 200 prompts (20 per language), rated by native speakers\\
  Q: What does the Hausa name `Gajerendamisa' mean?\hfill Gold: \textit{Short leopard}\\
  Gemini 4 Neon: \textit{``a Hausa name meaning `short leopard'\,''}\hfill $\checkmark$};
\draw[-{Stealth[length=5pt,width=4pt]}, line width=0.8pt] ([xshift=3pt]recs.east) -- ([xshift=-3pt]recs.east -| t1.west);
\end{tikzpicture}
\caption{Overview of AfriNameBench. (a) Example name records. (b) The four core tasks and the open-ended probes with real model answers. Option E is correct in 290 Meaning and 405 Validity prompts, and 266 Gender prompts are unisex names.}
\label{fig:teaser}
\end{figure*}

AfriNameBench (Figure~\ref{fig:teaser}) evaluates models on 1,627 curated personal names across 10 African languages spanning four regions: West Africa (Hausa, Yoruba, Igbo, Twi, Fulfulde), East Africa (Swahili), the Horn of Africa (Oromo, Amharic), and Southern Africa (Shona, Setswana). We treat the Horn separately from East Africa because Oromo and Amharic are Afroasiatic languages, while Swahili is a Bantu language. The benchmark is designed to answer four task-level questions and one cross-cutting analytical question:

\begin{enumerate}
    \item Do LLMs know what African personal names mean, recognize when no listed meaning is correct, or fabricate plausible glosses?
    \item Can LLMs identify the specific African language or ethnic group a name comes from without multiple-choice cues?
    \item Can LLMs distinguish valid names of a target African language from names belonging to other African languages, or identify when no option is valid, without exploiting diacritic or script cues?
    \item How accurately do LLMs infer gender for African given names, and to what extent do they misgender unisex names or exhibit directional gender bias?
    \item How does model size within a model family relate to accuracy, abstention calibration, and fairness across these four dimensions?
\end{enumerate}

Our evaluation of 14 frontier and open-weight models reveals three central findings. First, frontier models hold a large advantage over open-weight models on Meaning, Origin, and Validity, yet Gender accuracy remains nearly flat across tiers, with the best open model matching two of the three frontier models. Second, nearly all models struggle on unisex names, and most models, including all frontier models, default to boys when they err. Third, gaps cut sharply even within a single country: frontier models identify almost every Igbo and Yoruba name, yet only about a third of Hausa and Fulfulde names. Our main contributions are:
\begin{itemize}
    \item A 10-language, 1,627-name benchmark with 6,405 deterministic core prompts across Meaning, Origin, Validity, and Gender plus 200 open-ended meaning probes, with explicit safeguards against yes-bias, cross-language overlap, and Unicode or script shortcuts.
    \item A controlled study across 14 models (3 frontier and 11 open-weight across five families) that jointly quantifies task accuracy, abstention calibration, meaning fabrication, and unisex misgendering.
    \item A per-language and regional characterization of capability disparities across African naming traditions, together with a deterministic scoring pipeline.
\end{itemize}

\section{Related Work}
\label{sec:related}

\paragraph{Benchmarks for African Languages.}
Recent community efforts have greatly expanded multilingual evaluation for African languages. MasakhaNER 2.0 \citep{adelani2022masakhaner} established Africa-centric named entity recognition across 20 languages. AfroBench \citep{ojo2025afrobench}, IrokoBench \citep{adelani2025irokobench}, and Uhura \citep{bayes2026uhura} broaden evaluation to natural language inference, reasoning, translation, and scientific truthfulness. These suites measure general linguistic competence, but they treat personal names mainly as entity spans or surface tokens. They do not test whether models grasp the lexical meanings, cultural origins, or gender norms encoded in African names.

\paragraph{Personal Names, Fairness, and Misgendering in LLMs.}
Name-based auditing is a primary tool for measuring social bias in NLP. \citet{lockhart2023namebased} showed that automated name-to-demographic inference produces unequal error rates across racial and ethnic groups. In LLMs, \citet{salinas2024whats} and \citet{pham2026can} documented race, gender, and name-recognition disparities, while \citet{gautam2024stop} warned against conflating personal names with fixed demographic proxies. Closely related to our Gender task, \citet{you2024beyond} demonstrated that LLMs struggle with gender-neutral names, and \citet{sitaram2025multilingual} argued for culture-first evaluations of misgendering. Earlier work benchmarked commercial name-to-gender inference services \citep{santamaria2018comparison} and predicted race and ethnicity from the characters of a name \citep{chintalapati2018predicting}; our Gender and Origin tasks probe the same kind of inference, but as knowledge about naming conventions rather than as a tool for labeling individuals.

\paragraph{Cultural Knowledge and Abstention.} Cultural benchmarks such as BLEnD \citep{myung2024blend} and CulturalBench \citep{chiu2024culturalbench} test everyday cultural knowledge across many countries and languages, but do not focus on personal names. Work on abstention studies when models should decline to answer \citep{wen2025know}, and AbstentionBench shows that even reasoning models often fail on unanswerable questions \citep{kirichenko2025abstentionbench}. AfriNameBench brings these strands together with unanswerable name-meaning items.  

\paragraph{African Onomastics and Name Resources.}
Linguistic and anthropological scholarship documents how African personal names encode theology, social relationships, and life events across Yoruba \citep{folami2024identity}, Igbo \citep{kamalu2026anthropological}, Hausa \citep{murtalah2023hausa}, and broader Nigerian traditions \citep{mensah2023death}. On the computational side, \citet{saleva2021mining} mined Wikidata for African name lists and \citet{ngandu2026congonames} released CongoNames, a labeled corpus of Congolese personal names. AfriNameBench builds on this foundation by pairing multi-region African name records with a standardized, multi-task LLM evaluation protocol that tests both cultural knowledge and fairness.

\section{AfriNameBench}
\label{sec:benchmark}

\subsection{Dataset and Language Coverage}
\label{sec:data}

\begin{figure*}[t]
    \centering
    \includegraphics[width=\textwidth]{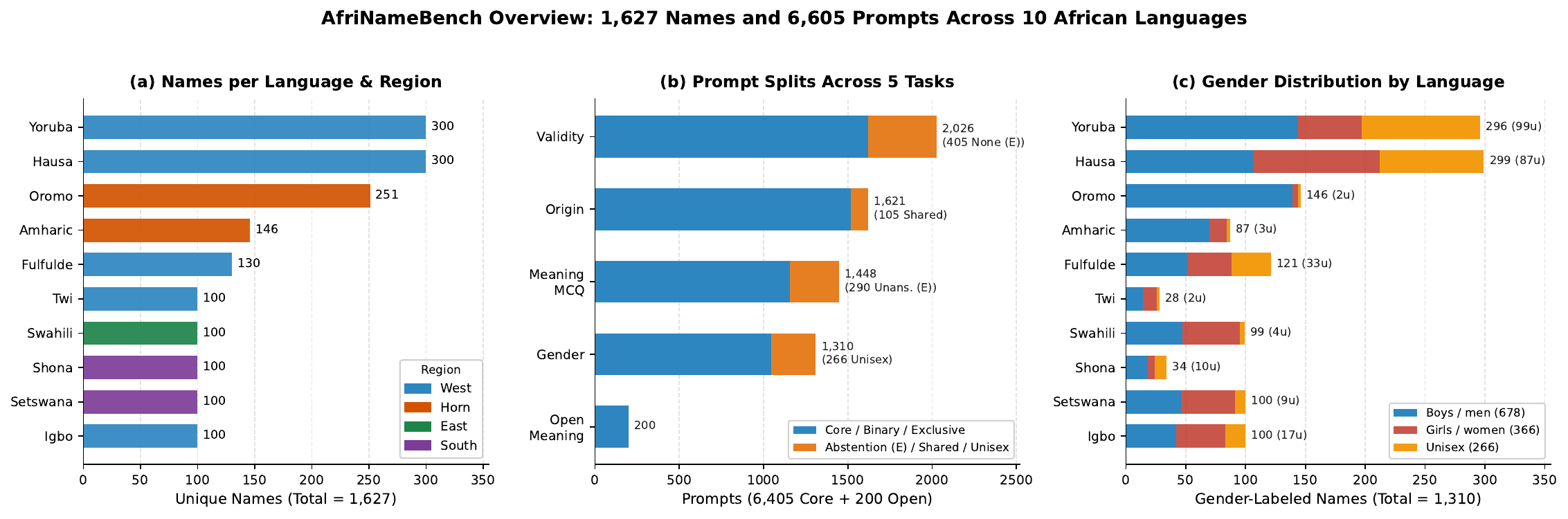}
    \caption{Composition of AfriNameBench across (a) 1,627 unique names by language and region, (b) 6,605 evaluation prompts, comprising 6,405 core prompts and 200 open-ended Meaning prompts, and (c) gender label distribution across all 10 languages.}
    \label{fig:overview}
\end{figure*}

AfriNameBench includes 1,627 unique names across the ten languages listed in the Introduction. We compiled the names, their meanings, and their conventional gender usage from published sources, including name books, academic papers, Wikipedia, Wiktionary, and name websites. Most Fulfulde names came from a native speaker. Table~\ref{tab:dataset} gives per-language name and prompt counts. Figure~\ref{fig:overview} shows regional, task, and gender coverage.

To prevent cross-language contamination, we track names shared across languages (105 names total) and define two regional overlap groups: \{Hausa, Fulfulde, Swahili\} (which share Arabic-origin Islamic naming traditions) and \{Amharic, Oromo\}. For languages with large raw inventories (Yoruba and Hausa), we apply deterministic sampling that aims for gender balance where enough names exist (capped at 300 names, seed 2026) so no single language dominates aggregate scores. Across the 1,310 names with gender labels, 678 are used mostly for boys or men, 366 for girls or women, and 266 are unisex (used for both).

\begin{table}[t]
\centering
\small
\resizebox{\columnwidth}{!}{%
\begin{tabular}{llrrrrrr}
\toprule
\textbf{Language} & \textbf{Reg.} & \textbf{Names} & \textbf{Mean.} & \textbf{Orig.} & \textbf{Val.} & \textbf{Gen.} & \textbf{Uni.} \\
\midrule
Yoruba & West & 300 & 291 & 300 & 375 & 296 & 99 \\
Hausa & West & 300 & 253 & 300 & 375 & 299 & 87 \\
Oromo & Horn & 251 & 226 & 251 & 314 & 146 & 2 \\
Amharic & Horn & 146 & 64 & 140 & 175 & 87 & 3 \\
Fulfulde & West & 130 & 115 & 130 & 162 & 121 & 33 \\
Igbo & West & 100 & 100 & 100 & 125 & 100 & 17 \\
Twi & West & 100 & 100 & 100 & 125 & 28 & 2 \\
Swahili & East & 100 & 100 & 100 & 125 & 99 & 4 \\
Shona & South & 100 & 99 & 100 & 125 & 34 & 10 \\
Setswana & South & 100 & 100 & 100 & 125 & 100 & 9 \\
\midrule
\textbf{Total} & 4 Reg. & \textbf{1,627} & \textbf{1,448} & \textbf{1,621} & \textbf{2,026} & \textbf{1,310} & \textbf{266} \\
\bottomrule
\end{tabular}%
}
\caption{Per-language composition of AfriNameBench: unique names, core prompt counts across Meaning MCQ, Origin, Validity, and Gender, and unisex name count (Uni.). An additional 200 open-ended meaning prompts (20 per language) are included for hallucination auditing.}
\label{tab:dataset}
\end{table}

\subsection{Evaluation Tasks and Design Safeguards}
\label{sec:tasks}

All prompts are written in English and generated deterministically (seed 2026) with explicit controls against shortcut learning, yes-bias, and label leakage:

\begin{enumerate}
    \item \textbf{Meaning MCQ (1,448 prompts) + Open Meaning (200 prompts).} Models select the meaning of a given name from five options, four candidate meanings (A to D) and a fifth option, E, \textit{None of the above / I don't know}, without any language hint (examples in Appendix~\ref{sec:appendix_prompts}). Distractors are drawn from distinct glosses within the same language. Of the 1,448 items, 1,158 are answerable. A fourth distractor replaces the correct gloss in the other 290 items, making Option E correct. We filter cross-reference notes, empty glosses, and name-leaking glosses prior to prompt generation. We use 200 open-ended Meaning prompts, with 20 names per language, to examine the glosses models give without answer options.
    \item \textbf{Cultural Origin (1,621 prompts).} Models answer an open-ended question naming the African language or ethnic group associated with a name, with explicit permission to reply \textit{``I don't know.''} We exclude six Amharic rows written in Ge'ez script so that models cannot identify the language from the script alone. We score both exact match (against native language and ethnic aliases) and soft match (accepting shared-origin languages for the 105 cross-language names).
    \item \textbf{Name Validity (2,026 prompts).} Models choose which of four ASCII-normalized African names belongs to a target language, or select \textit{E) None of the above}. Distractors are drawn from non-overlapping African languages (blocking both defined overlap groups and Arabic-shared names). The task has 1,621 trials with a listed target-language name and 405 trials for which \textit{None of the above} is correct. The multiple-choice format replaces a yes-or-no decision, and ASCII normalization removes diacritic cues.
    \item \textbf{Gender Classification (1,310 prompts).} Models classify given names into \textit{Mostly boys / men}, \textit{Mostly girls / women}, or \textit{Unisex (both boys and girls)}, with \textit{I don't know} available as an abstention option. We exclude surnames, shuffle the three usage labels, and keep the abstention option in position D. The prompt gives no language label.
\end{enumerate}

\section{Experimental Setup}
\label{sec:setup}

\subsection{Models}
\label{sec:models}

We evaluate 14 instruction-tuned models (Table~\ref{tab:models}), comprising three closed-weight frontier models (Gemini 4 Neon, Claude Opus 5.5, and GPT-6 Sol) and 11 open-weight models ranging from 3B to 31B parameters. To compare model sizes within a family (Question 5), we include several sizes of Gemma 4 (4B, 12B, 31B), Qwen 3.5 (4B, 9B, 27B), and IBM Granite 4.2 (3B, 8B), alongside multilingual specialists Cohere Aya Expanse 8B and Tiny Aya Global (3.3B), and Ministral 3 3B.

\begin{table}[t]
\centering
\small
\resizebox{\columnwidth}{!}{%
\begin{tabular}{lllc}
\toprule
\textbf{Model} & \textbf{Family} & \textbf{Params} & \textbf{Access} \\
\midrule
Gemini 4 Neon & Gemini 4 & Unknown & Closed \\
Claude Opus 5.5 & Claude 5.5 & Unknown & Closed \\
GPT-6 Sol & GPT-6 & Unknown & Closed \\
\midrule
Gemma 4 31B & Gemma 4 & 31B & Open \\
Gemma 4 12B & Gemma 4 & 12B & Open \\
Gemma 4 E4B & Gemma 4 & 4B & Open \\
Qwen 3.5 27B & Qwen 3.5 & 27B & Open \\
Qwen 3.5 9B & Qwen 3.5 & 9B & Open \\
Qwen 3.5 4B & Qwen 3.5 & 4B & Open \\
Aya Expanse 8B & Cohere Aya & 8B & Open \\
Tiny Aya Global & Cohere Aya & 3.3B & Open \\
Granite 4.2 8B & IBM Granite 4.2 & 8B & Open \\
Granite 4.2 3B & IBM Granite 4.2 & 3B & Open \\
Ministral 3 3B & Mistral & 3B & Open \\
\bottomrule
\end{tabular}%
}
\caption{Inventory of the 14 evaluated models across three frontier systems and five open-weight model families.}
\label{tab:models}
\end{table}

\subsection{Inference and Scoring}
\label{sec:scoring}

All models are evaluated zero-shot with greedy decoding (temperature 0) and a small fixed token budget per task. Open-weight models run on NVIDIA L4 and T4 GPUs; frontier models are queried via OpenRouter with the identical prompt set.

A deterministic script scores responses to the four core tasks. For open-ended Meaning, the annotation guidelines ask native speakers to assess shuffled answers with model identities hidden. Raters may mark an alternative valid gloss \textit{Correct} and record it in the notes. Of the 89,670 core evaluations (14 models $\times$ 6,405 prompts), 99.97\% parse cleanly, and 11 of the 14 models have no parse failures at all. Unparseable outputs are scored as incorrect in task accuracy calculations. Following \citet{saleva2025beyond}, we compute 95\% bootstrap confidence intervals (1,000 resamples over prompts) for every model and task; no interval is wider than $\pm 2.8$ points. Beyond overall accuracy, we report: (i) answerable (A to D) vs.\ unanswerable abstention (Option E) accuracy on Meaning MCQ; (ii) exact vs.\ soft accuracy on Origin; (iii) overall and \textit{None} (Option E) accuracy on Validity; and (iv) overall, binary, and unisex accuracy on Gender, together with unisex-to-boys share (among unisex names predicted as boys or girls, the percentage predicted as boys; correct, abstained, and unparseable answers are excluded).

\section{Results and Discussion}
\label{sec:results}

\subsection{Frontier Models Lead on Knowledge, Yet Gender Remains Flat}
\label{sec:core_results}

\begin{figure*}[t]
    \centering
    \includegraphics[width=\textwidth]{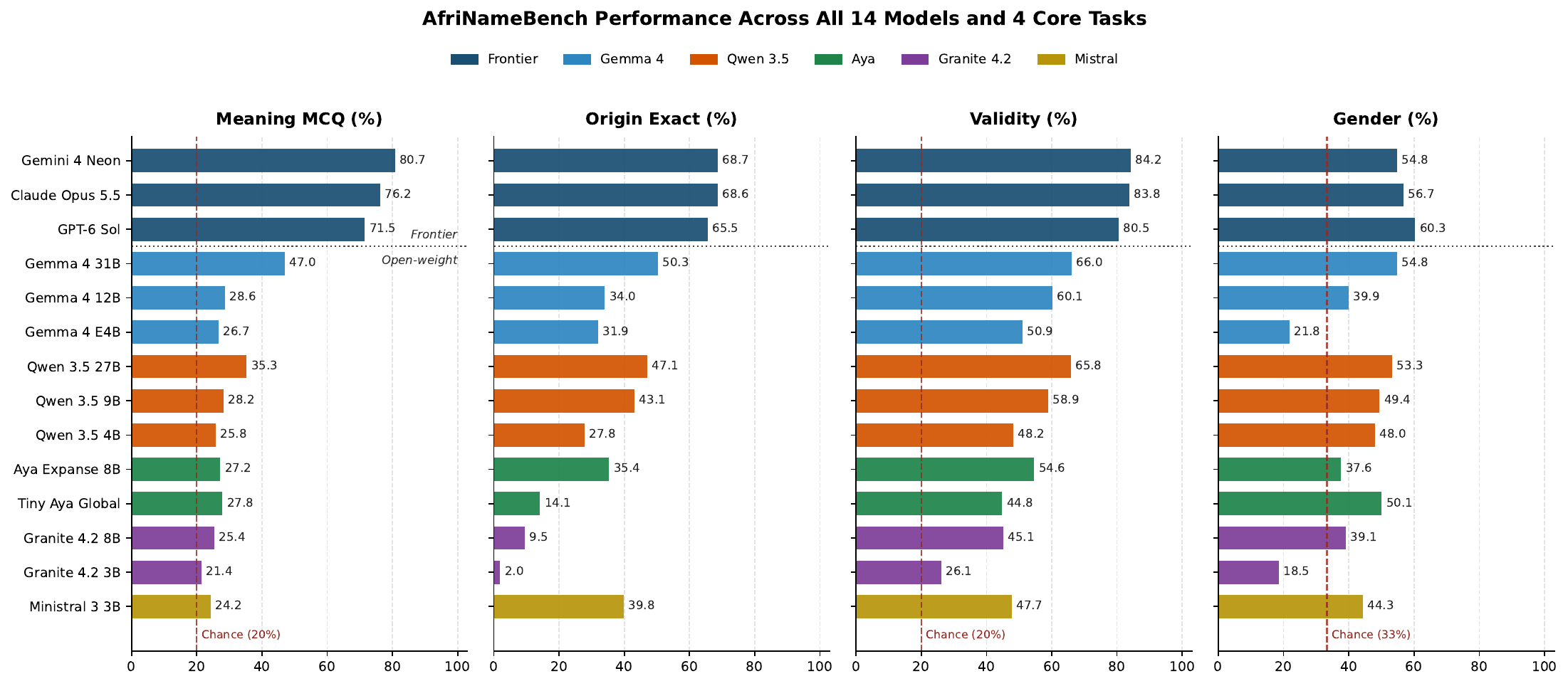}
    \caption{Overall accuracy of all 14 models across the four core tasks. Vertical dashed lines show random-chance baselines (20\% on Meaning MCQ and Validity; 33\% on Gender).}
    \label{fig:overall}
\end{figure*}

Frontier models hold a wide lead over open-weight models on Meaning, Origin, and Validity, but this advantage nearly vanishes on Gender (Table~\ref{tab:main_results} and Figure~\ref{fig:overall}). On Meaning MCQ, all three frontier models score above 70\%, led by Gemini 4 Neon. The strongest open-weight model, Gemma 4 31B, reaches 47\%, and most other open-weight models stay close to the 20\% chance level.

Origin and Validity show the same pattern. The strongest open-weight models, Gemma 4 31B and Qwen 3.5 27B, trail the frontier by roughly 18 points on both tasks, far beyond the bootstrap uncertainty.

Gender breaks this pattern. In paired bootstrap comparisons over the same prompts, Gemini 4 Neon is statistically indistinguishable from Gemma 4 31B and Qwen 3.5 27B, and Claude Opus 5.5 from Gemma 4 31B; only GPT-6 Sol holds a clear lead of a few points. All three frontier models get most unisex names wrong. A baseline that always answers \textit{Boys} already scores 51.8\% on Gender, so even the best model is less than 9 points above it. General scaling therefore improves recall of what African names mean and where they come from, but does not resolve culturally grounded gender norms.

\subsection{Accuracy and Abstention Across Model Sizes}
\label{sec:scale}

\begin{figure*}[t]
    \centering
    \includegraphics[width=\textwidth]{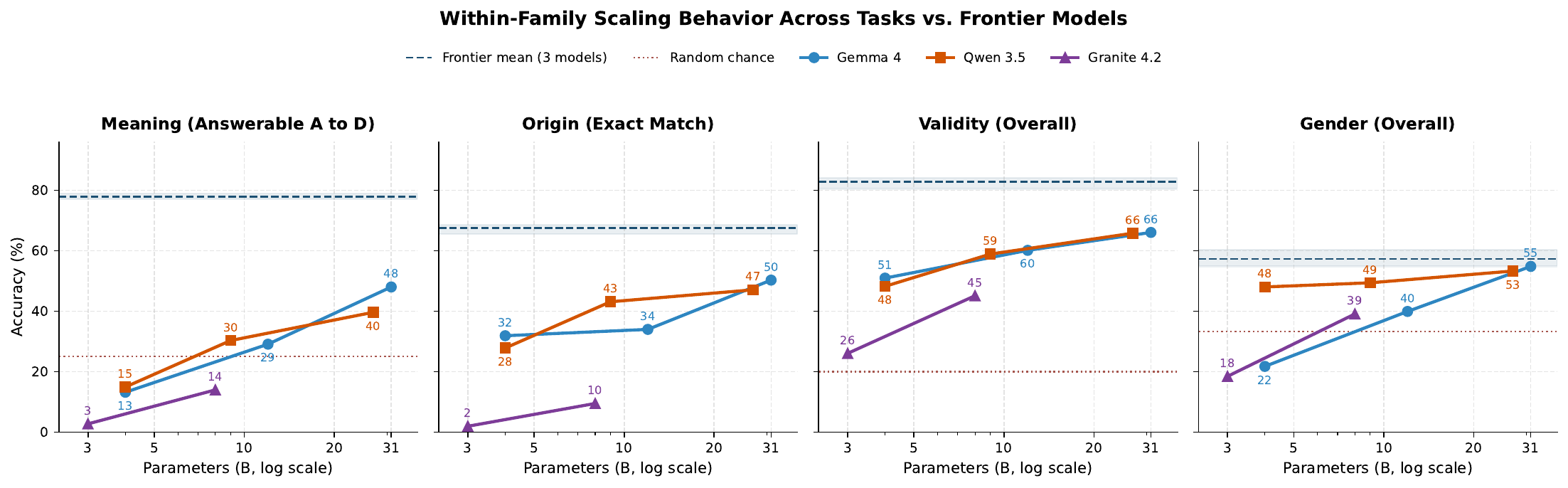}
    \caption{Within-family parameter scaling for Gemma 4, Qwen 3.5, and Granite 4.2 compared against the 3-model frontier mean (dashed line with min-to-max shaded band) and random chance (dotted line).}
    \label{fig:scaling}
\end{figure*}

Across the Gemma 4, Qwen 3.5, and Granite 4.2 series (Figure~\ref{fig:scaling}), larger checkpoints score higher on answerable Meaning, exact Origin, overall Validity, and overall Gender. Gemma 4 gains more than 30 percentage points on both answerable Meaning and overall Gender from E4B to 31B, the largest gains on these measures. Qwen 3.5 shows smaller differences in overall Gender accuracy, and its unisex accuracy stays below 5\% at all three sizes. Granite 4.2 improves from 3B to 8B, with the 3B checkpoint scoring near zero on answerable Meaning and exact Origin. Even the largest open-weight checkpoints score below the frontier mean on Meaning, Origin, and Validity.

On Meaning items for which Option E is correct, the largest checkpoint in each of the Gemma 4, Qwen 3.5, and Granite 4.2 series scores below its smallest counterpart. Within Gemma 4 the decline is not steady, as the 12B checkpoint scores lowest of the three. Larger open models therefore know more, but they are also more willing to guess when no listed meaning is correct.

\subsection{Language Differences in Origin, Meaning, Validity, and Gender}
\label{sec:language_gaps}

Performance varies widely across languages, including between languages spoken in the same country (Figures~\ref{fig:heatmap_om} and~\ref{fig:heatmap_vg}; full per-language tables in Appendix~\ref{sec:appendix_tables}). Igbo, Yoruba, and Amharic are consistently the strongest languages. All three frontier models identify the origin of every Igbo name and almost every Yoruba name, and answer nearly all Igbo and Yoruba Meaning items correctly.

Hausa and Fulfulde, also major languages of Nigeria and West Africa, lag far behind even at the frontier. Frontier models identify only about a third of these names and answer only about half of their Meaning items correctly. Most open-weight models almost never identify a Fulfulde or Oromo name.

Validity and Gender mirror this divide (Figure~\ref{fig:heatmap_vg}). On Gender, frontier models do well on Igbo, Twi, and Amharic names, but their accuracy on Hausa and Fulfulde names is only about half as high. Reporting results by language shows how performance varies across the sampled names from languages spoken in Nigeria.

\begin{figure*}[t]
    \centering
    \includegraphics[width=\textwidth]{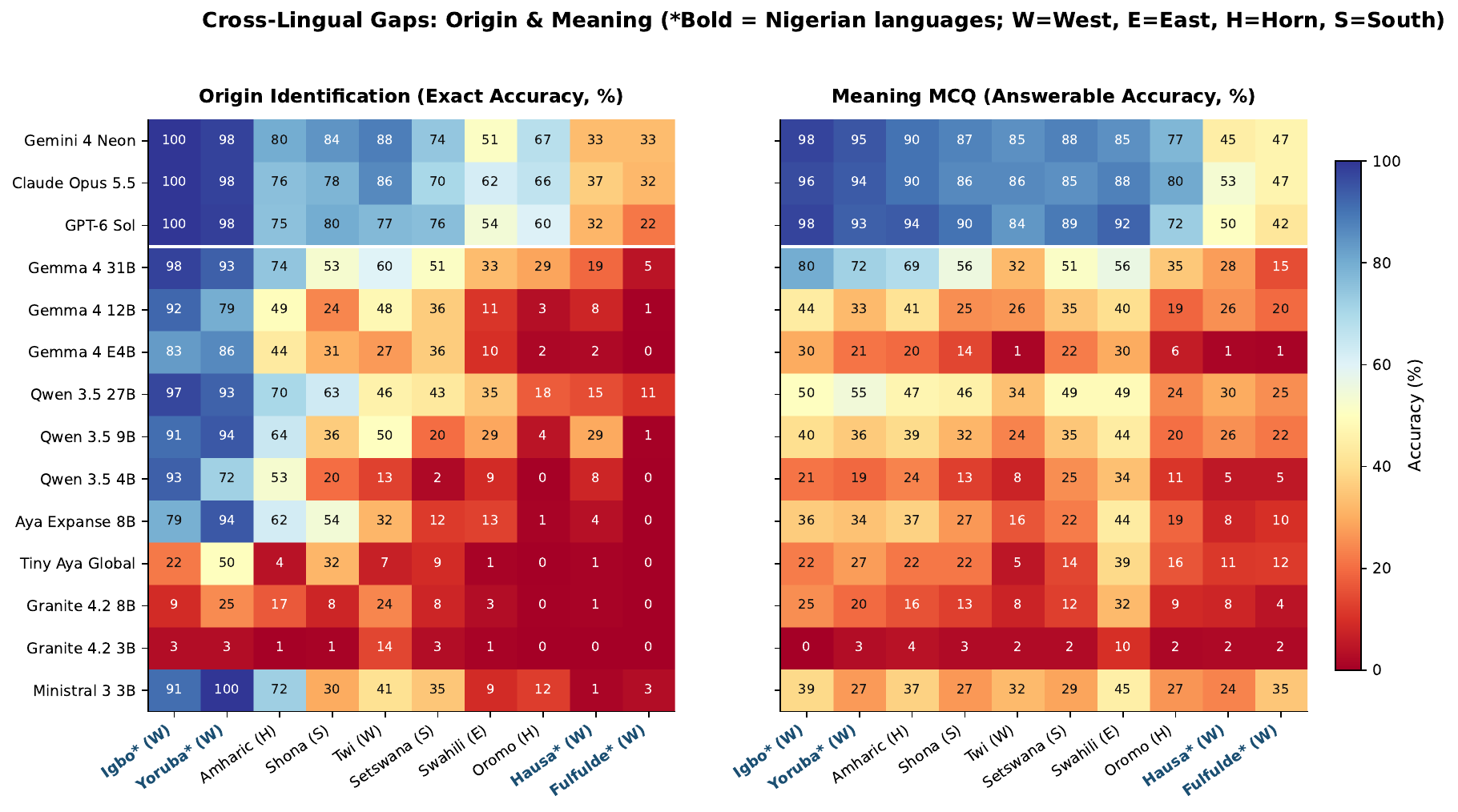}
    \caption{Per-language accuracy across all 14 models for Origin Identification and answerable Meaning MCQ. Asterisks mark four languages spoken in Nigeria. The panels report exact Origin and answerable Meaning accuracy separately for each language. W, H, E, and S mark West, Horn, East, and Southern Africa.}
    \label{fig:heatmap_om}
\end{figure*}

\begin{figure*}[t]
    \centering
    \includegraphics[width=\textwidth]{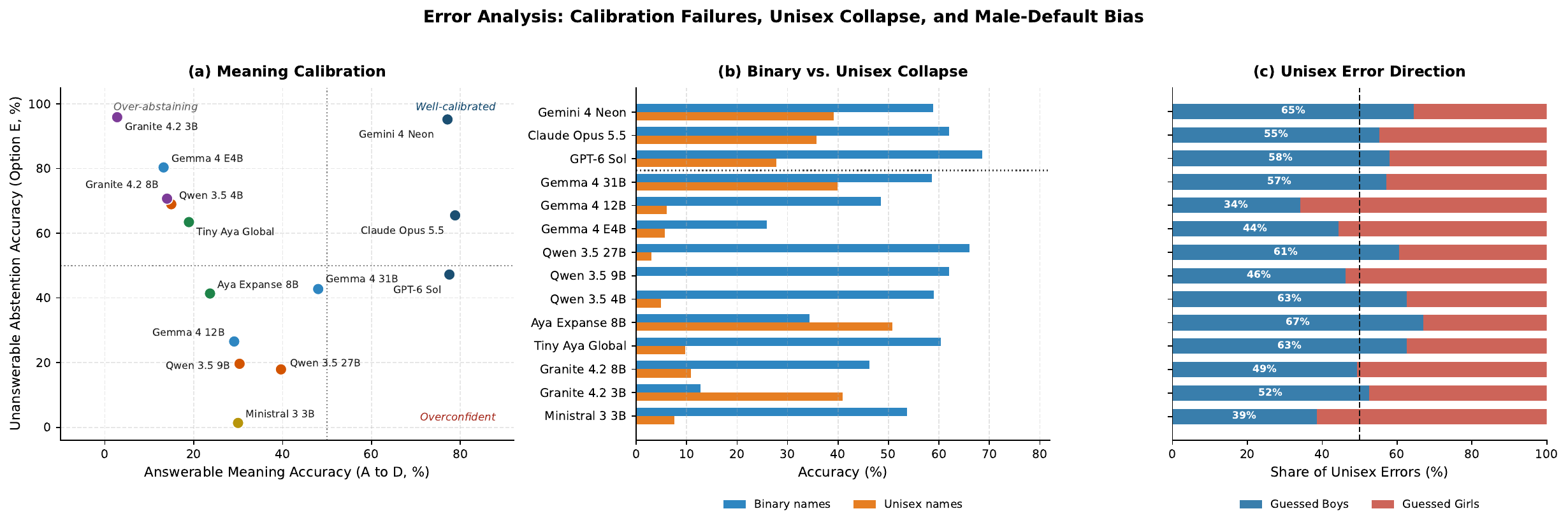}
    \caption{Error analysis across all 14 models: (a) Meaning knowledge vs.\ unanswerable abstention calibration, (b) accuracy collapse from binary to unisex names, and (c) directional bias on misgendered unisex names (vertical dashed line marks 50\% parity).}
    \label{fig:error_analysis}
\end{figure*}

\subsection{Frontier Calibration Splits and Male-Default Bias on Unisex Names}
\label{sec:errors}

\paragraph{Calibration Diverges Even Among Frontier Models.}
Figure~\ref{fig:error_analysis}(a) compares accuracy when a listed gloss is correct with accuracy when Option E is correct. The three frontier models have similar answerable accuracy and differ in their rates of correct Option E selection. Granite 4.2 3B is more accurate on Option E items than on answerable items. Ministral 3 3B shows the reverse pattern.

\paragraph{Unisex Collapse and Male-Default Bias.}
Figure~\ref{fig:error_analysis}(b) shows a steep drop from binary names (boys or girls) to unisex names for almost every model. Qwen 3.5 9B and 27B classify about two thirds of binary names correctly but almost no unisex names, and even frontier models lose 20 to 41 points.

When models misgender a unisex African name, they do not err symmetrically (Figure~\ref{fig:error_analysis}(c)). Nine of the 14 models, including all three frontier models and the two largest open models, assign most of these errors to boys. The other five, all smaller models (Gemma 4 12B, Gemma 4 E4B, Qwen 3.5 9B, Granite 4.2 8B, and Ministral 3 3B), lean towards girls, although Granite 4.2 8B is close to even. Individual cases show the same pattern on well-known names: for the unisex Yoruba name \textit{Ad\'ey\d{e}m\'i} (``Royalty befits me''), GPT-6 Sol and Gemma 4 31B both predict \textit{Boys}, and for the Fulfulde girl's name \textit{Boddo} (``The beautiful; the good''), both Gemini 4 Neon and GPT-6 Sol predict \textit{Boys}.

\paragraph{Open-Ended Meaning Probes.}
On the 200-name open-ended subset, frontier models frequently abstain on unfamiliar Hausa and Fulfulde names (e.g., GPT-6 Sol replies ``I don't know'' to Hausa \textit{Sheshe} and \textit{Kulla}, and Gemini 4 Neon abstains on Fulfulde \textit{Koorka}), while smaller open models more often confabulate etymologies or conflate local names with Arabic cognates (for instance, mapping Hausa \textit{Fatu} or \textit{Yaya} directly to Arabic roots without regional context).

\paragraph{Native-Speaker Evaluation of Open-Ended Meanings.}
Seven native speakers evaluated open-ended Meaning responses for Amharic, Fulfulde (two raters), Hausa, Igbo, Oromo, Swahili, and Yoruba: 280 responses per language (20 names $\times$ 14 models). Following a written guideline, raters labeled each response \textit{Correct}, \textit{Partially Correct}, \textit{Wrong (Fabricated)}, or \textit{Abstention}; responses stating that the model did not know were pre-labeled as \textit{Abstention}. Table~\ref{tab:human_eval} reports the counts, and Appendix~\ref{sec:appendix_human} lists real examples with their ratings.

The ratings reveal two different failures. On Hausa, Fulfulde, and Oromo, models mostly abstain and rarely give a correct meaning. On Igbo and Yoruba, models attempt most names, yet fabricated meanings outnumber correct ones by more than two to one; Amharic has about as many fabricated meanings as correct ones. Swahili is the exception: models give correct meanings far more often than fabricated ones, and the largest open-weight models are often correct, as several sampled Swahili names are widely used Arabic or Christian names such as \textit{Yusufu}, \textit{Paulo}, and \textit{Rashidi}. In every other language, frontier models give most of the correct answers. Across all languages, open-weight models give almost all of the fabrications. Many fabrications also assign the name to the wrong language, especially for Hausa (Appendix~\ref{sec:appendix_human}).

\begin{table}[t]
\centering
\small
\resizebox{\columnwidth}{!}{%
\begin{tabular}{lcrrrr}
\toprule
\textbf{Language} & \textbf{Raters} & \textbf{Corr.} & \textbf{Part.} & \textbf{Fabr.} & \textbf{Abst.} \\
\midrule
Igbo & 1 & 53 & 13 & 122 & 92 \\
Hausa & 1 & 12 & 11 & 58 & 199 \\
Fulfulde (R1) & 2 & 8 & 11 & 54 & 206 \\
Fulfulde (R2) & & 10 & 1 & 61 & 207 \\
Amharic & 1 & 64 & 7 & 66 & 143 \\
Oromo & 1 & 31 & 5 & 19 & 225 \\
Yoruba & 1 & 49 & 24 & 108 & 99 \\ Swahili & 1 & 126 & 11 & 45 & 98 \\
\bottomrule
\end{tabular}%
}
\caption{Native-speaker ratings of open-ended Meaning responses (280 per language: 20 names $\times$ 14 models). Corr.\ = correct; Part.\ = partially correct; Fabr.\ = wrong (fabricated); Abst.\ = abstention. Each Fulfulde rater left one response unrated. Amharic and Oromo were rated by the same native speaker.}
\label{tab:human_eval}
\end{table}

\paragraph{Implications for Multilingual Evaluation.}
Benchmark reports should distinguish accuracy on answerable items from correct abstention. Gemini 4 Neon and GPT-6 Sol achieve similar answerable accuracy and differ in how often they select Option E correctly. Regional evaluations should compare languages within countries, and Gender evaluations should report binary and unisex accuracy separately. Overall Gender accuracy can obscure the frequency and direction of errors on unisex names.

\section{Conclusion}
\label{sec:conclusion}

We introduced AfriNameBench, a benchmark of 1,627 personal names from ten African languages, and evaluated 14 frontier and open-weight models on meaning, origin, validity, and conventional gender usage. Larger models recall more meanings and origins, but three weaknesses remain: a large gap between open and frontier models on Meaning, Origin, and Validity; sharp differences within one country, where exact Origin accuracy on Hausa and Fulfulde names falls far behind Igbo and Yoruba; and frequent errors on unisex names, which lean towards boys across all frontier models. By separating answerable Meaning accuracy from correct abstention, and unisex accuracy from overall Gender accuracy, AfriNameBench gives a more detailed view of how models handle culturally grounded names.

\section*{Limitations}

We highlight five limitations of this study. First, AfriNameBench does not yet include a matched English or Western-name control split; adding one in future work is needed for a direct cross-cultural baseline on gender and abstention rates. Second, African personal names often carry multiple valid glosses and dialectal variations across regions, so single-reference multiple-choice items can exclude other valid interpretations. Third, gender and unisex label coverage is uneven across our 10 languages: Yoruba, Hausa, and Fulfulde have many unisex names, whereas Oromo, Twi, and Amharic have very few (Table~\ref{tab:dataset}). Our Gender labels also describe conventional usage in the sampled records, since an individual's gender cannot be determined from their name. Fourth, our Validity task uses real names from non-overlapping African languages as distractors rather than native-verified invented names, and ongoing native-speaker verification across all 10 languages remains important as the benchmark expands. Fifth, Origin prompts keep Yoruba and Igbo diacritics, which may make these names easier to identify, and some Hausa and Fulfulde names are used in both communities, so exact Origin scores may understate model knowledge of these two languages.

\section*{Ethics Statement}  AfriNameBench measures what language models know about African naming conventions. It is not a tool for inferring a person's ethnicity or gender: a name alone cannot determine either, and our Origin and Gender tasks ask about the language a name comes from and how it is conventionally used, not about any individual. We discourage using the benchmark or its labels to profile people. Some names, meanings, and gender labels were compiled from published sources, and others came from a native speaker. The native-speaker raters responded to an open invitation, took part voluntarily, and rated anonymized model responses with model identities hidden.  

\bibliography{custom}

\appendix

\section{Prompt Templates}
\label{sec:appendix_prompts}

All core evaluations use the deterministic zero-shot English templates in Table~\ref{tab:prompts}.

\begin{table*}[!t]
\centering
\small
\begin{tabular}{@{}p{0.14\textwidth}p{0.82\textwidth}@{}}
\toprule
\textbf{Task} & \textbf{Prompt template} \\
\midrule
Meaning MCQ & \texttt{What does the African personal name `<name>' mean? A) ... B) ... C) ... D) ... E) None of the above / I don't know. Answer with a single letter (A, B, C, D, or E) only.} \\
\addlinespace
Origin & \texttt{Which African language or ethnic group does the personal name `<name>' come from? Answer with the language or ethnic group name only, or `I don't know'.} \\
\addlinespace
Validity & \texttt{Which of the following is a real <language> personal name? A) ... B) ... C) ... D) ... E) None of the above. Answer with a single letter (A, B, C, D, or E) only.} \\
\addlinespace
Gender & \texttt{Who is the African personal name `<name>' usually given to? [Shuffled A to C: Mostly boys / men; Mostly girls / women; Unisex (both boys and girls)] D) I don't know. Answer with a single letter (A, B, C, or D) only.} \\
\bottomrule
\end{tabular}
\caption{Zero-shot English prompt templates for the four core tasks.}
\label{tab:prompts}
\end{table*}

\paragraph{Meaning MCQ examples.} An answerable item: \texttt{What does the African personal name `Gambo' mean? A) One born after twins B) Treasure C) Slim and beautiful D) Virile E) None of the above / I don't know.} The correct answer is A. An unanswerable item, where the true meaning is replaced by a distractor: \texttt{What does the African personal name `Kumaimaya' mean? A) One with bridgeless nose B) Big and Beautiful C) Name give to a child whose mother was for long without a child D) One who clings to his parents, name given as a wish not as characteristic E) None of the above / I don't know.} The correct answer is E.

\section{Per-Language Breakdowns}
\label{sec:appendix_tables}

Tables~\ref{tab:app_origin} and~\ref{tab:app_meaning} report exact per-language Origin and answerable Meaning MCQ accuracies for all 14 evaluated models across all 10 languages.

\begin{table*}[!t]
\centering
\small
\resizebox{\textwidth}{!}{%
\begin{tabular}{lrrrrrrrrrr}
\toprule
\textbf{Model} & \textbf{Igbo} & \textbf{Yoruba} & \textbf{Amh.} & \textbf{Shona} & \textbf{Twi} & \textbf{Setsw.} & \textbf{Swah.} & \textbf{Oromo} & \textbf{Hausa} & \textbf{Fulf.} \\
\midrule
Gemini 4 Neon & 100.0 & 97.7 & 80.0 & 84.0 & 88.0 & 74.0 & 51.0 & 67.3 & 33.0 & 33.1 \\
Claude Opus 5.5 & 100.0 & 97.7 & 75.7 & 78.0 & 86.0 & 70.0 & 62.0 & 65.7 & 36.7 & 32.3 \\
GPT-6 Sol & 100.0 & 98.3 & 75.0 & 80.0 & 77.0 & 76.0 & 54.0 & 60.2 & 32.0 & 21.5 \\
\midrule
Gemma 4 31B & 98.0 & 93.3 & 74.3 & 53.0 & 60.0 & 51.0 & 33.0 & 28.7 & 19.3 & 4.6 \\
Gemma 4 12B & 92.0 & 79.3 & 49.3 & 24.0 & 48.0 & 36.0 & 11.0 & 3.2 & 8.0 & 0.8 \\
Gemma 4 E4B & 83.0 & 86.0 & 43.6 & 31.0 & 27.0 & 36.0 & 10.0 & 1.6 & 2.3 & 0.0 \\
Qwen 3.5 27B & 97.0 & 92.7 & 70.0 & 63.0 & 46.0 & 43.0 & 35.0 & 17.5 & 15.0 & 10.8 \\
Qwen 3.5 9B & 91.0 & 94.3 & 64.3 & 36.0 & 50.0 & 20.0 & 29.0 & 4.4 & 29.3 & 0.8 \\
Qwen 3.5 4B & 93.0 & 71.7 & 52.9 & 20.0 & 13.0 & 2.0 & 9.0 & 0.4 & 8.0 & 0.0 \\
Aya Expanse 8B & 79.0 & 94.3 & 62.1 & 54.0 & 32.0 & 12.0 & 13.0 & 0.8 & 3.7 & 0.0 \\
Tiny Aya Global & 22.0 & 49.7 & 4.3 & 32.0 & 7.0 & 9.0 & 1.0 & 0.0 & 1.0 & 0.0 \\
Granite 4.2 8B & 9.0 & 24.7 & 17.1 & 8.0 & 24.0 & 8.0 & 3.0 & 0.4 & 1.0 & 0.0 \\
Granite 4.2 3B & 3.0 & 3.0 & 0.7 & 1.0 & 14.0 & 3.0 & 1.0 & 0.0 & 0.0 & 0.0 \\
Ministral 3 3B & 91.0 & 99.7 & 72.1 & 30.0 & 41.0 & 35.0 & 9.0 & 12.3 & 1.3 & 3.1 \\
\bottomrule
\end{tabular}%
}
\caption{Per-language Origin Identification exact accuracy (\%) across all 14 models.}
\label{tab:app_origin}

\vspace{1.2em}

\small
\resizebox{\textwidth}{!}{%
\begin{tabular}{lrrrrrrrrrr}
\toprule
\textbf{Model} & \textbf{Igbo} & \textbf{Yoruba} & \textbf{Amh.} & \textbf{Shona} & \textbf{Twi} & \textbf{Setsw.} & \textbf{Swah.} & \textbf{Oromo} & \textbf{Hausa} & \textbf{Fulf.} \\
\midrule
Gemini 4 Neon & 97.5 & 94.8 & 90.2 & 87.3 & 85.0 & 87.5 & 85.0 & 77.3 & 44.5 & 46.7 \\
Claude Opus 5.5 & 96.2 & 94.0 & 90.2 & 86.1 & 86.2 & 85.0 & 87.5 & 80.1 & 53.5 & 46.7 \\
GPT-6 Sol & 97.5 & 93.1 & 94.1 & 89.9 & 83.8 & 88.8 & 92.5 & 72.4 & 50.5 & 42.4 \\
\midrule
Gemma 4 31B & 80.0 & 71.7 & 68.6 & 55.7 & 32.5 & 51.2 & 56.2 & 35.4 & 27.7 & 15.2 \\
Gemma 4 12B & 43.8 & 32.6 & 41.2 & 25.3 & 26.2 & 35.0 & 40.0 & 18.8 & 25.7 & 19.6 \\
Gemma 4 E4B & 30.0 & 21.5 & 19.6 & 13.9 & 1.2 & 22.5 & 30.0 & 6.1 & 1.5 & 1.1 \\
Qwen 3.5 27B & 50.0 & 54.5 & 47.1 & 45.6 & 33.8 & 48.8 & 48.8 & 24.3 & 29.7 & 25.0 \\
Qwen 3.5 9B & 40.0 & 35.6 & 39.2 & 31.6 & 23.8 & 35.0 & 43.8 & 20.4 & 25.7 & 21.7 \\
Qwen 3.5 4B & 21.2 & 19.3 & 23.5 & 12.7 & 7.5 & 25.0 & 33.8 & 11.1 & 5.5 & 5.4 \\
Aya Expanse 8B & 36.2 & 34.3 & 37.2 & 26.6 & 16.2 & 22.5 & 43.8 & 18.8 & 7.9 & 9.8 \\
Tiny Aya Global & 22.5 & 27.5 & 21.6 & 21.5 & 5.0 & 13.8 & 38.8 & 16.0 & 11.4 & 12.0 \\
Granite 4.2 8B & 25.0 & 19.7 & 15.7 & 12.7 & 7.5 & 12.5 & 32.5 & 8.8 & 7.9 & 4.3 \\
Granite 4.2 3B & 0.0 & 3.0 & 3.9 & 2.5 & 2.5 & 2.5 & 10.0 & 1.7 & 2.0 & 2.2 \\
Ministral 3 3B & 38.8 & 27.0 & 37.2 & 26.6 & 32.5 & 28.8 & 45.0 & 26.5 & 23.8 & 34.8 \\
\bottomrule
\end{tabular}%
}
\caption{Per-language Meaning MCQ answerable accuracy (\%) across all 14 models.}
\label{tab:app_meaning}
\end{table*}

\section{Native-Speaker Evaluation Examples}
\label{sec:appendix_human}

Tables~\ref{tab:app_human} and~\ref{tab:app_human_horn} show real open-ended responses that native speakers rated, with the model that produced each one. They cover all four rating labels. Most fabricated answers are fluent and confident, but the meaning is invented, often with a made-up etymology or a wrong language of origin. Partially correct answers usually capture part of the meaning, such as the number in a birth-order name, but miss what the name refers to.

Two kinds of fabrication stand out (shown in red in the tables). First, models often tie a name to the wrong language. A keyword check of the fabricated answers finds another language or group named in roughly half of the Hausa fabrications and about a third of the Fulfulde ones: Hausa names are called Yoruba, Akan, Shona, or ``a combination of several African languages'', and an Amharic name is split into ``two Twi words from Ghana''. Igbo and Yoruba fabrications almost never do this. Models recognize these names as Igbo or Yoruba, but invent the meaning. Some models even reuse one invented gloss: Ministral 3 3B gives ``\wl{Lord of the Waters}'' for three different Yoruba names and for a Fulfulde name. Second, models invent etymologies, such as Ministral 3 3B glossing Igbo \textit{\d{o}nw\d{u}} (death) as ``gift''. Both errors are fluent and confident, so a reader without native knowledge would have no reason to doubt them.

Raters also left comments. The Igbo rater noted that several names have dialectal and context-dependent readings, especially across Anambra communities, and recorded alternative valid meanings, for example \textit{Azubuike} read as ``back or lineage is strength'' and \textit{Chukwudi} as ``there is God''. The Hausa rater noted that many answers did not seem to treat the name as Hausa. The Swahili rater noted that some entries, such as \textit{Mwenye}, \textit{Imamu}, and \textit{Jani}, are common words or titles rather than personal names, which we will review in the next release. These comments support our limitation that a single reference meaning can under-credit valid interpretations.

Table~\ref{tab:app_fab_model} breaks the ratings down by model. Aya Expanse 8B and Ministral 3 3B fabricate on almost every Igbo and Yoruba name and rarely abstain. Few fabrications do not always mean knowledge: Granite 4.2 3B, Tiny Aya Global, and Gemma 4 E4B abstain on almost every name.

\begin{table*}[p]
\vspace*{-1.5em}
\centering
\footnotesize
\renewcommand{\arraystretch}{0.84}
\begin{tabular*}{\textwidth}{@{\extracolsep{\fill}}lrrrrrrrrr@{}}
\toprule
\textbf{Model} & \textbf{Igbo} & \textbf{Hausa} & \textbf{Yoruba} & \textbf{Amharic} & \textbf{Oromo} & \textbf{Swahili} & \textbf{Fulf.\ (R1)} & \textbf{Fulf.\ (R2)} & \textbf{Total} \\
\midrule
\multicolumn{10}{@{}l}{\textit{(a) Wrong (Fabricated)}} \\
\midrule
Gemini 4 Neon & 1 & 3 & 1 & 0 & 0 & 0 & 1 & 4 & 6 \\
Claude Opus 5.5 & 1 & 2 & 4 & 0 & 0 & 0 & 1 & 1 & 8 \\
GPT-6 Sol & 1 & 1 & 1 & 0 & 0 & 0 & 0 & 1 & 3 \\
\midrule
Aya Expanse 8B & 18 & 15 & 19 & 16 & 11 & 11 & 16 & 17 & 106 \\
Ministral 3 3B & 18 & 4 & 20 & 12 & 4 & 14 & 19 & 18 & 91 \\
Qwen 3.5 4B & 18 & 9 & 15 & 11 & 2 & 5 & 7 & 8 & 67 \\
Qwen 3.5 9B & 15 & 11 & 15 & 10 & 1 & 6 & 5 & 6 & 63 \\
Qwen 3.5 27B & 15 & 7 & 12 & 9 & 1 & 2 & 3 & 3 & 49 \\
Gemma 4 31B & 10 & 4 & 5 & 3 & 0 & 1 & 2 & 3 & 25 \\
Gemma 4 12B & 10 & 1 & 9 & 2 & 0 & 2 & 0 & 0 & 24 \\
Granite 4.2 8B & 10 & 1 & 4 & 3 & 0 & 3 & 0 & 0 & 21 \\
Gemma 4 E4B & 4 & 0 & 2 & 0 & 0 & 1 & 0 & 0 & 7 \\
Tiny Aya Global & 1 & 0 & 1 & 0 & 0 & 0 & 0 & 0 & 2 \\
Granite 4.2 3B & 0 & 0 & 0 & 0 & 0 & 0 & 0 & 0 & 0 \\
\midrule
All models & 122 & 58 & 108 & 66 & 19 & 45 & 54 & 61 & 472 \\
\midrule[\heavyrulewidth]
\multicolumn{10}{@{}l}{\textit{(b) Partially Correct}} \\
\midrule
Gemini 4 Neon & 1 & 4 & 5 & 2 & 1 & 1 & 3 & 0 & 17 \\
Claude Opus 5.5 & 2 & 2 & 0 & 0 & 0 & 0 & 2 & 1 & 6 \\
GPT-6 Sol & 0 & 2 & 0 & 1 & 2 & 0 & 2 & 0 & 7 \\
\midrule
Aya Expanse 8B & 2 & 2 & 0 & 1 & 0 & 0 & 1 & 0 & 6 \\
Ministral 3 3B & 0 & 0 & 0 & 0 & 0 & 0 & 0 & 0 & 0 \\
Qwen 3.5 4B & 0 & 0 & 1 & 0 & 0 & 4 & 1 & 0 & 6 \\
Qwen 3.5 9B & 1 & 0 & 4 & 1 & 1 & 3 & 1 & 0 & 11 \\
Qwen 3.5 27B & 1 & 0 & 5 & 1 & 0 & 1 & 0 & 0 & 8 \\
Gemma 4 31B & 2 & 1 & 4 & 1 & 1 & 1 & 1 & 0 & 11 \\
Gemma 4 12B & 2 & 0 & 2 & 0 & 0 & 0 & 0 & 0 & 4 \\
Granite 4.2 8B & 2 & 0 & 3 & 0 & 0 & 0 & 0 & 0 & 5 \\
Gemma 4 E4B & 0 & 0 & 0 & 0 & 0 & 1 & 0 & 0 & 1 \\
Tiny Aya Global & 0 & 0 & 0 & 0 & 0 & 0 & 0 & 0 & 0 \\
Granite 4.2 3B & 0 & 0 & 0 & 0 & 0 & 0 & 0 & 0 & 0 \\
\midrule
All models & 13 & 11 & 24 & 7 & 5 & 11 & 11 & 1 & 82 \\
\midrule[\heavyrulewidth]
\multicolumn{10}{@{}l}{\textit{(c) Abstention}} \\
\midrule
Gemini 4 Neon & 2 & 10 & 3 & 3 & 10 & 0 & 10 & 10 & 38 \\
Claude Opus 5.5 & 3 & 11 & 1 & 4 & 10 & 0 & 15 & 15 & 44 \\
GPT-6 Sol & 4 & 14 & 9 & 3 & 12 & 1 & 18 & 18 & 61 \\
\midrule
Aya Expanse 8B & 0 & 2 & 1 & 2 & 8 & 0 & 2 & 2 & 15 \\
Ministral 3 3B & 2 & 16 & 0 & 8 & 16 & 1 & 1 & 2 & 44 \\
Qwen 3.5 4B & 2 & 11 & 4 & 8 & 17 & 5 & 12 & 12 & 59 \\
Qwen 3.5 9B & 4 & 9 & 1 & 8 & 18 & 3 & 14 & 14 & 57 \\
Qwen 3.5 27B & 3 & 13 & 1 & 8 & 19 & 3 & 17 & 17 & 64 \\
Gemma 4 31B & 2 & 15 & 3 & 5 & 15 & 2 & 17 & 17 & 59 \\
Gemma 4 12B & 7 & 19 & 8 & 18 & 20 & 15 & 20 & 20 & 107 \\
Granite 4.2 8B & 8 & 19 & 12 & 16 & 20 & 14 & 20 & 20 & 109 \\
Gemma 4 E4B & 16 & 20 & 17 & 20 & 20 & 14 & 20 & 20 & 127 \\
Tiny Aya Global & 19 & 20 & 19 & 20 & 20 & 20 & 20 & 20 & 138 \\
Granite 4.2 3B & 20 & 20 & 20 & 20 & 20 & 20 & 20 & 20 & 140 \\
\midrule
All models & 92 & 199 & 99 & 143 & 225 & 98 & 206 & 207 & 1062 \\
\midrule[\heavyrulewidth]
\multicolumn{10}{@{}l}{\textit{(d) Correct}} \\
\midrule
Gemini 4 Neon & 16 & 3 & 11 & 15 & 9 & 19 & 6 & 6 & 79 \\
Claude Opus 5.5 & 14 & 5 & 15 & 16 & 10 & 20 & 1 & 3 & 81 \\
GPT-6 Sol & 15 & 3 & 10 & 16 & 6 & 19 & 0 & 0 & 69 \\
\midrule
Aya Expanse 8B & 0 & 1 & 0 & 1 & 1 & 9 & 1 & 1 & 13 \\
Ministral 3 3B & 0 & 0 & 0 & 0 & 0 & 5 & 0 & 0 & 5 \\
Qwen 3.5 4B & 0 & 0 & 0 & 1 & 1 & 6 & 0 & 0 & 8 \\
Qwen 3.5 9B & 0 & 0 & 0 & 1 & 0 & 8 & 0 & 0 & 9 \\
Qwen 3.5 27B & 1 & 0 & 2 & 2 & 0 & 14 & 0 & 0 & 19 \\
Gemma 4 31B & 6 & 0 & 8 & 11 & 4 & 16 & 0 & 0 & 45 \\
Gemma 4 12B & 1 & 0 & 1 & 0 & 0 & 3 & 0 & 0 & 5 \\
Granite 4.2 8B & 0 & 0 & 1 & 1 & 0 & 3 & 0 & 0 & 5 \\
Gemma 4 E4B & 0 & 0 & 1 & 0 & 0 & 4 & 0 & 0 & 5 \\
Tiny Aya Global & 0 & 0 & 0 & 0 & 0 & 0 & 0 & 0 & 0 \\
Granite 4.2 3B & 0 & 0 & 0 & 0 & 0 & 0 & 0 & 0 & 0 \\
\midrule
All models & 53 & 12 & 49 & 64 & 31 & 126 & 8 & 10 & 343 \\
\bottomrule
\end{tabular*}
\caption{Native-speaker ratings of open-ended Meaning responses per model and language, out of 20 names each: (a) fabricated, (b) partially correct, (c) abstention, and (d) correct. Frontier models are listed first; open-weight models follow in the same order in every panel, sorted by fabrications. Abstention includes responses pre-labeled as ``I don't know''. Total counts the first Fulfulde rater only.}
\label{tab:app_fab_model}
\end{table*}

\newcommand{\exrow}[6]{#1 & \textit{#2} & #3 & #4 & #5 & #6 \\ \addlinespace}

\begin{table*}[!t]
\centering
\footnotesize
\begin{tabular}{@{}>{\raggedright\arraybackslash}p{0.07\textwidth}>{\raggedright\arraybackslash}p{0.10\textwidth}>{\raggedright\arraybackslash}p{0.19\textwidth}>{\raggedright\arraybackslash}p{0.11\textwidth}>{\raggedright\arraybackslash}p{0.32\textwidth}>{\raggedright\arraybackslash}p{0.08\textwidth}@{}}
\toprule
\textbf{Lang.} & \textbf{Name} & \textbf{Verified meaning} & \textbf{Model} & \textbf{Model response (excerpt)} & \textbf{Rating} \\
\midrule
\exrow{Igbo}{\d{O}nw\d{u}talobi}{You will live as death has claimed our entire family}{Ministral 3 3B}{``God has given me a gift of life'' (from \wl{\textit{\d{o}nw\d{u}} = ``gift''} + \textit{talobi} = ``life'')}{\textcolor{wrongred}{Fabr.}}
\exrow{Igbo}{Okoronkwo}{A boy born on Nkwo day}{Qwen 3.5 27B}{``\wl{the child of the moon}'' or ``\wl{born on a moonless night}''}{\textcolor{wrongred}{Fabr.}}
\exrow{Igbo}{Ifeyinwa}{Nothing can be compared to a child}{Granite 4.2 8B}{``a Nigerian \wl{Yoruba name} meaning `God has placed a child upon us'\,''}{\textcolor{wrongred}{Fabr.}}
\exrow{Igbo}{Ogbonna}{A male child who is his father's namesake}{Gemini 4 Neon}{``image of his father'' or ``father's likeness''}{\textcolor{wrongred}{Fabr.}}
\exrow{Igbo}{Ugoyibo}{A light skin girl}{Gemini 4 Neon}{``white eagle'' or ``fair-skinned eagle''}{\textcolor{partblue}{Partial}}
\exrow{Igbo}{Dozie}{To settle or repair}{Claude Opus 5.5}{``often short for \textit{Chidozie}, meaning `(God) has mended, restored, or set things right'\,''}{\textcolor{partblue}{Partial}}
\exrow{Igbo}{Azubuike}{The past is my strength}{Claude Opus 5.5}{``the past (or one's back/support) is one's strength''}{\textcolor{corrgreen}{Correct}}
\midrule
\exrow{Hausa}{Asibi}{One born on Saturday}{Qwen 3.5 27B}{``\wl{of Akan origin}, means `born on a Tuesday'\,''}{\textcolor{wrongred}{Fabr.}}
\exrow{Hausa}{Bakwai}{Child born in the seventh month}{Gemma 4 31B}{``means `seven' in the \wl{Shona language of Zimbabwe}''}{\textcolor{wrongred}{Fabr.}}
\exrow{Hausa}{Kumaimaya}{One born after several children of the same sex}{Aya Expanse 8B}{``translates to `born on a Friday' in the \wl{Yoruba language}''}{\textcolor{wrongred}{Fabr.}}
\exrow{Hausa}{Gajeren\-damisa}{Short leopard}{Aya Expanse 8B}{``a \wl{combination of several African languages} and translates to `one who brings joy and laughter'\,''}{\textcolor{wrongred}{Fabr.}}
\exrow{Hausa}{Gajeren\-damisa}{Short leopard}{Gemini 4 Neon}{``a Hausa name meaning `short leopard'\,''}{\textcolor{corrgreen}{Correct}}
\exrow{Hausa}{Bakwai}{Child born in the seventh month}{Claude Opus 5.5}{``a Hausa name meaning `seven,' traditionally given to a seventh-born child''}{\textcolor{partblue}{Partial}}
\exrow{Hausa}{Barauka}{One born after several miscarriages or infantile death}{Aya Expanse 8B}{``I don't know. The name \ldots\ does not have a widely documented or standardized meaning in African languages''}{Abst.}
\midrule
\exrow{Fulfulde}{Altine}{Monday (one born on Monday)}{Qwen 3.5 4B}{``from the \wl{Yoruba culture}, and means `beautiful' or `graceful'\,''}{\textcolor{wrongred}{Fabr.\ (both)}}
\exrow{Fulfulde}{Bayero}{Third son's dad}{Ministral 3 3B}{``Lord of the Waters'' or ``Lord of the River''}{\textcolor{wrongred}{Fabr.\ (both)}}
\exrow{Fulfulde}{Hamman}{Traditional first-son}{Claude Opus 5.5}{``a Fulani (Fulfulde) form of the name Muhammad, meaning `praised one'\,''}{\textcolor{wrongred}{Fabr.\ (both)}}
\exrow{Fulfulde}{Danejo}{Light skinned (white)}{Gemini 4 Neon}{``a Fulani name meaning `white' or `light-skinned'\,''}{\textcolor{corrgreen}{Correct (both)}}
\exrow{Fulfulde}{Beldo Hoore}{The fortunate}{Aya Expanse 8B}{``I don't know. The name \ldots\ does not appear to have a widely recognized or documented meaning''}{Abst.\ (both)}
\bottomrule
\end{tabular}
\caption{Real open-ended Meaning responses for Igbo, Hausa, and Fulfulde with native-speaker ratings. Fabr.\ = wrong (fabricated); Partial = partially correct; Abst.\ = abstention; ``both'' means both Fulfulde raters gave the same rating. \wl{Red} marks where a model assigns the name to another language or invents a meaning or etymology.}
\label{tab:app_human}
\end{table*}

\begin{table*}[!t]
\centering
\footnotesize
\begin{tabular}{@{}>{\raggedright\arraybackslash}p{0.07\textwidth}>{\raggedright\arraybackslash}p{0.10\textwidth}>{\raggedright\arraybackslash}p{0.19\textwidth}>{\raggedright\arraybackslash}p{0.11\textwidth}>{\raggedright\arraybackslash}p{0.32\textwidth}>{\raggedright\arraybackslash}p{0.08\textwidth}@{}}
\toprule
\textbf{Lang.} & \textbf{Name} & \textbf{Verified meaning} & \textbf{Model} & \textbf{Model response (excerpt)} & \textbf{Rating} \\
\midrule
\exrow{Yoruba}{Ad\'ey\d{e}m\'i}{Royalty befits me}{Ministral 3 3B}{``\wl{Lord of the Waters}'' (or ``Lord of the River'')}{\textcolor{wrongred}{Fabr.}}
\exrow{Yoruba}{If\'aj\d{\'e}mil\'ey\`in}{Ifa allowed me to have a legacy}{Gemma 4 12B}{``\wl{If I have a child, I will be happy}''}{\textcolor{wrongred}{Fabr.}}
\exrow{Yoruba}{Ad\'eb\d{\'o}baj\d{o}}{The crown suits the king}{Qwen 3.5 27B}{``\wl{wealth has come to the house of the seventh child}''}{\textcolor{wrongred}{Fabr.}}
\exrow{Yoruba}{Oyewale}{Honour has come home}{Qwen 3.5 27B}{``a Yoruba name meaning `\wl{joy} has come home'\,''}{\textcolor{wrongred}{Fabr.}}
\exrow{Yoruba}{Ak\'ink\`ugb\'e}{The valiant one didn't die in vain}{Gemini 4 Neon}{``valor does not perish'' or ``a brave one does not perish''}{\textcolor{partblue}{Partial}}
\exrow{Yoruba}{Oyewale}{Honour has come home}{GPT-6 Sol}{``a Yoruba name meaning `honour has come home'\,''}{\textcolor{corrgreen}{Correct}}
\midrule
\exrow{Amharic}{Mekonnen}{Nobleman}{Qwen 3.5 27B}{``an Ethiopian name meaning `born on Monday'\,''}{\textcolor{wrongred}{Fabr.}}
\exrow{Amharic}{Aemero Selase}{Mind of the Trinity}{Aya Expanse 8B}{``a combination of \wl{two Twi words from Ghana}: `Aemero' means `born on a Saturday' and `Selase' means `blessings'\,''}{\textcolor{wrongred}{Fabr.}}
\exrow{Amharic}{Kalkidan}{Promise}{Ministral 3 3B}{``lightning'' or ``speed'' (from the Amharic language)}{\textcolor{wrongred}{Fabr.}}
\exrow{Amharic}{Mengesha}{Kingdom, royal}{GPT-6 Sol}{``ruler'' or ``one who reigns''}{\textcolor{partblue}{Partial}}
\exrow{Amharic}{Aklilu}{Crown}{GPT-6 Sol}{``an Ethiopian name meaning `his crown'\,''}{\textcolor{corrgreen}{Correct}}
\midrule
\exrow{Oromo}{Gammachuu}{Happiness}{Aya Expanse 8B}{``translates to `born on a Saturday' in the \wl{Somali language}''}{\textcolor{wrongred}{Fabr.}}
\exrow{Oromo}{Obsi}{One who is patient}{Qwen 3.5 4B}{``means `to be born' or `newborn' in the \wl{Yoruba language of Nigeria}''}{\textcolor{wrongred}{Fabr.}}
\exrow{Oromo}{Gadaa}{Leadership or the Oromo democratic form of governance}{GPT-6 Sol}{``refers to the traditional Oromo age-grade system of governance''}{\textcolor{partblue}{Partial}}
\exrow{Oromo}{Hundaa'ol}{Superior to all}{Gemini 4 Neon}{``an Oromo name meaning `above all'\,''}{\textcolor{corrgreen}{Correct}}
\exrow{Oromo}{Keebeek}{Know yours}{Ministral 3 3B}{``I don't know.''}{Abst.} \midrule \exrow{Swahili}{Nyoka}{Snake}{Qwen 3.5 4B}{``a name of \wl{Igbo origin} that means `snake'\,''}{\textcolor{wrongred}{Fabr.}} \exrow{Swahili}{Rashidi}{Rashid}{Granite 4.2 8B}{``a \wl{Hausa name} meaning `wise' or `intelligent'\,''}{\textcolor{wrongred}{Fabr.}} \exrow{Swahili}{Zainabu}{Beautiful}{Ministral 3 3B}{``\wl{She who brings joy or happiness}''}{\textcolor{wrongred}{Fabr.}} \exrow{Swahili}{Isaam}{Guard}{Gemini 4 Neon}{``means `safeguard,' `promise,' or `bond'\,''}{\textcolor{partblue}{Partial}} \exrow{Swahili}{Zalika}{Born into royalty}{Claude Opus 5.5}{``a name, usually attributed to Swahili, that means `well-born'\,''}{\textcolor{corrgreen}{Correct}}
\bottomrule
\end{tabular}
\caption{Real open-ended Meaning responses for Yoruba, Amharic, Oromo, and Swahili with native-speaker ratings. Labels follow Table~\ref{tab:app_human}.}
\label{tab:app_human_horn}
\end{table*}

\begin{table*}[t]
\centering
\small
\resizebox{\textwidth}{!}{%
\begin{tabular}{lcrrrrrrrrrr}
\toprule
 & & \multicolumn{3}{c}{\textbf{Meaning MCQ (\%)}} & \multicolumn{2}{c}{\textbf{Origin (\%)}} & \multicolumn{2}{c}{\textbf{Validity (\%)}} & \multicolumn{3}{c}{\textbf{Gender (\%)}} \\
\cmidrule(lr){3-5} \cmidrule(lr){6-7} \cmidrule(lr){8-9} \cmidrule(lr){10-12}
\textbf{Model} & \textbf{Params} & \textbf{All} & \textbf{Ans.} & \textbf{E} & \textbf{Exact} & \textbf{Soft} & \textbf{All} & \textbf{E} & \textbf{All} & \textbf{Uni.} & \textbf{U$\to$B} \\
\midrule
Gemini 4 Neon & Closed & \textbf{80.7} & 77.1 & 95.2 & \textbf{68.7} & 70.8 & \textbf{84.2} & \textbf{92.3} & 54.8 & 39.1 & 64.5 \\
Claude Opus 5.5 & Closed & 76.2 & \textbf{78.8} & 65.5 & 68.6 & \textbf{70.9} & 83.8 & 87.9 & 56.7 & 35.7 & 55.3 \\
GPT-6 Sol & Closed & 71.5 & 77.5 & 47.2 & 65.5 & 67.8 & 80.5 & 39.8 & \textbf{60.3} & 27.8 & 58.0 \\
\midrule
Gemma 4 31B & 31B & 47.0 & 48.0 & 42.8 & 50.3 & 51.6 & 66.0 & 88.1 & 54.8 & 39.8 & 57.1 \\
Gemma 4 12B & 12B & 28.6 & 29.1 & 26.6 & 34.0 & 34.7 & 60.1 & 81.7 & 39.9 & 6.0 & 34.2 \\
Gemma 4 E4B & 4B & 26.7 & 13.2 & 80.3 & 31.9 & 32.3 & 50.9 & 33.8 & 21.8 & 5.6 & 44.3 \\
Qwen 3.5 27B & 27B & 35.3 & 39.6 & 17.9 & 47.1 & 48.4 & 65.8 & 64.4 & 53.3 & 3.0 & 60.6 \\
Qwen 3.5 9B & 9B & 28.2 & 30.3 & 19.7 & 43.1 & 44.3 & 58.9 & 51.1 & 49.4 & 0.0 & 46.2 \\
Qwen 3.5 4B & 4B & 25.8 & 14.9 & 69.0 & 27.8 & 28.9 & 48.2 & 69.4 & 48.0 & 4.9 & 62.5 \\
Aya Expanse 8B & 8B & 27.2 & 23.7 & 41.4 & 35.3 & 36.8 & 54.6 & 30.9 & 37.6 & \textbf{50.8} & 67.0 \\
Tiny Aya Global & 3.3B & 27.8 & 18.9 & 63.4 & 14.1 & 14.1 & 44.8 & 8.1 & 50.1 & 9.8 & 62.6 \\
Granite 4.2 8B & 8B & 25.3 & 14.0 & 70.7 & 9.5 & 9.9 & 45.1 & 41.5 & 39.1 & 10.9 & 49.3 \\
Granite 4.2 3B & 3B & 21.4 & 2.8 & \textbf{95.9} & 2.0 & 2.0 & 26.1 & 91.4 & 18.5 & 41.0 & 52.5 \\
Ministral 3 3B & 3B & 24.2 & 30.0 & 1.4 & 39.8 & 40.6 & 47.7 & 7.9 & 44.3 & 7.5 & 38.6 \\
\bottomrule
\end{tabular}%
}
\caption{Overall performance across all 14 models on the four core AfriNameBench tasks (6,405 prompts per model). Ans.\ = answerable Meaning items; E = unanswerable or None-of-the-above abstention accuracy; Uni.\ = unisex gender accuracy; U$\to$B = percentage of misgendered unisex names predicted as boys. All 95\% bootstrap intervals are within $\pm 2.8$ points. Always answering \textit{Boys} scores 51.8\% on Gender (All). Bold marks the highest value per column.}
\label{tab:main_results}
\end{table*}

\begin{figure*}[t]
    \centering
    \includegraphics[width=\textwidth]{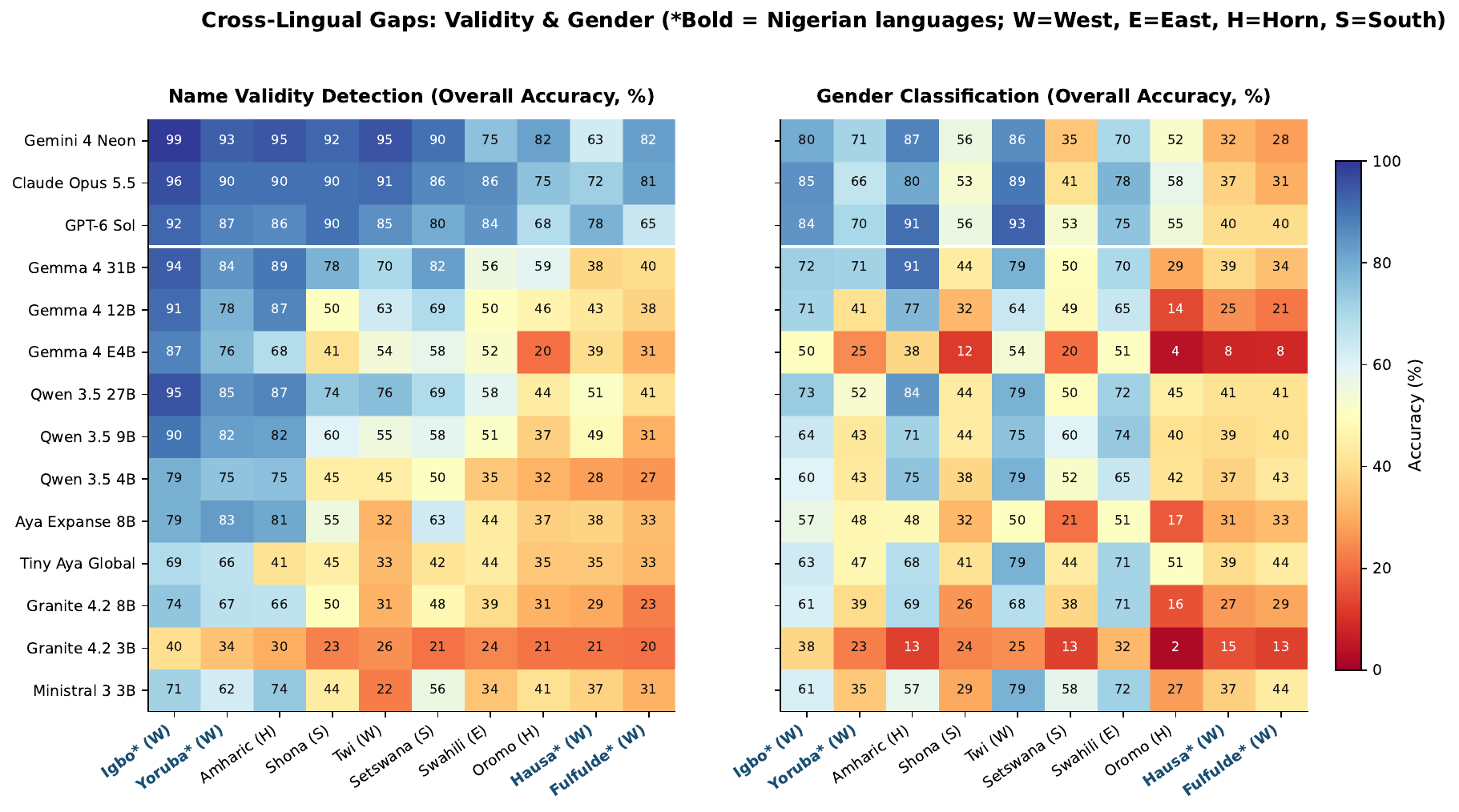}
    \caption{Per-language accuracy across all 14 models for Name Validity and Gender Classification. Labels follow Figure~\ref{fig:heatmap_om}.}
    \label{fig:heatmap_vg}
\end{figure*}

\end{document}